\documentclass[letterpaper]{article}
\usepackage{aaai2027}
\usepackage[hyphens]{url}
\usepackage{graphicx}
\usepackage{natbib}
\usepackage{caption}
\usepackage{booktabs}
\usepackage{multirow}
\usepackage{amsmath,amssymb}

\graphicspath{{figures/}}

\newcommand{\method}{SPoC}
\newcommand{\sharpbase}{SHARP}
\newcommand{\segabase}{SEGA}

\title{\method: Training-Free Selective Positional Control for High-Resolution Remote-Sensing Diffusion}
\author{
Yiheng Wang, Qing Zhou, Zhiyuan Zhao,
Yuan Yuan, Kang Liu, Junyu Gao\corresponding
}
\affiliations{
Northwestern Polytechnical University, Xi'an, China\\
wangyiheng2003@mail.nwpu.edu.cn, chautsing@gmail.com, zhiyuan\_zhao@mail.nwpu.edu.cn\\
y.yuan1.ieee@gmail.com, lincoln.liu@nwpu.edu.cn, gjy3035@gmail.com
}

\begin{document}

\maketitle

\begin{abstract}
High-resolution remote-sensing synthesis is important for jointly depicting wide-area layouts and fine-grained infrastructure, but directly training diffusion transformers at such resolutions is prohibitively expensive because self-attention scales quadratically with image tokens.
Training-free resolution promotion through RoPE extrapolation alleviates this cost.
RoPE divides Q and K channels into pairs associated with different spatial frequencies, yet existing methods correct the full pair set regardless of Q/K activity and leave image-token K/V undifferentiated across regions.
This overlooks unequal RoPE-pair activity, directional geometry, and regional variation in structural complexity.
To address these limitations, we propose \method, a training-free method that selectively adjusts positional encoding and attention during inference.
\method{} identifies consistently active RoPE pairs in Q/K interactions and selects a compact active-pair bank.
Within the bank, SPoC calibrates RoPE phases through frequency blending and uses local structural cues to guide separate height and width responses.
Finally, \method{} increases the K/V contribution of informative regions through blockwise relevance-uncertainty routing.
Across six high-resolution generation settings spanning $1536{\times}1536$ to $2560{\times}2560$ (2.4--6.6 megapixels), \method{} achieves state-of-the-art performance, with increasingly pronounced gains at higher resolutions.
\end{abstract}

\begin{links}
    \link{Code}{https://github.com/WangyiHeng03/SPoC}
    \par\mbox{\textbf{Supplementary material} --- https://github.com/}Wang\-yi\-Heng03/\allowbreak SPoC/\allowbreak blob/\allowbreak main/\allowbreak docs/\allowbreak Sup\-ple\-men\-tary.pdf
\end{links}

\section{Introduction}

Remote-sensing images must jointly represent wide-area organization and fine-grained roads, buildings, and small objects \cite{gao2024nwpumoc,rong2026unicbench,zhang2026boosting}, making high-resolution synthesis important for depicting both within a single scene.
Such synthesis can expand scene diversity for classification and potentially support ship and aircraft detection, as well as road and building extraction when suitable annotations are available \cite{yang2025mmo}.
Diffusion transformers (DiTs) provide strong generative priors, but their usable image sizes remain constrained by the resolutions seen during training \cite{dosovitskiy2021vit,peebles2023dit,esser2024sd3}.
Extending this range through resolution-specific training or fine-tuning is costly because self-attention scales quadratically with image-token count \cite{vaswani2017attention}.
These constraints have motivated growing interest in training-free resolution promotion from pretrained models.

Training-free high-resolution synthesis broadly follows two routes: direct inference and multi-stage guidance.
Direct-inference methods modify denoising, positional encoding, or attention within a single high-resolution sampling process \cite{issachar2026dype}.
In contrast, multi-stage methods generate a base-resolution image or trajectory and use it to guide high-resolution sampling \cite{bu2025hiflowtrainingfreehighresolutionimage,du2024imaxmaximizeresolutionpotential,koh2025scalediffhigherresolutionimagesynthesis}.
Although effective, they introduce additional inference stages, depend on the quality of the low-resolution guide, and do not improve the model's intrinsic ability to extrapolate to higher resolutions.
Therefore, this work focuses on direct resolution extrapolation.

\begin{figure*}[!t]
    \centering
    \includegraphics[width=\textwidth]{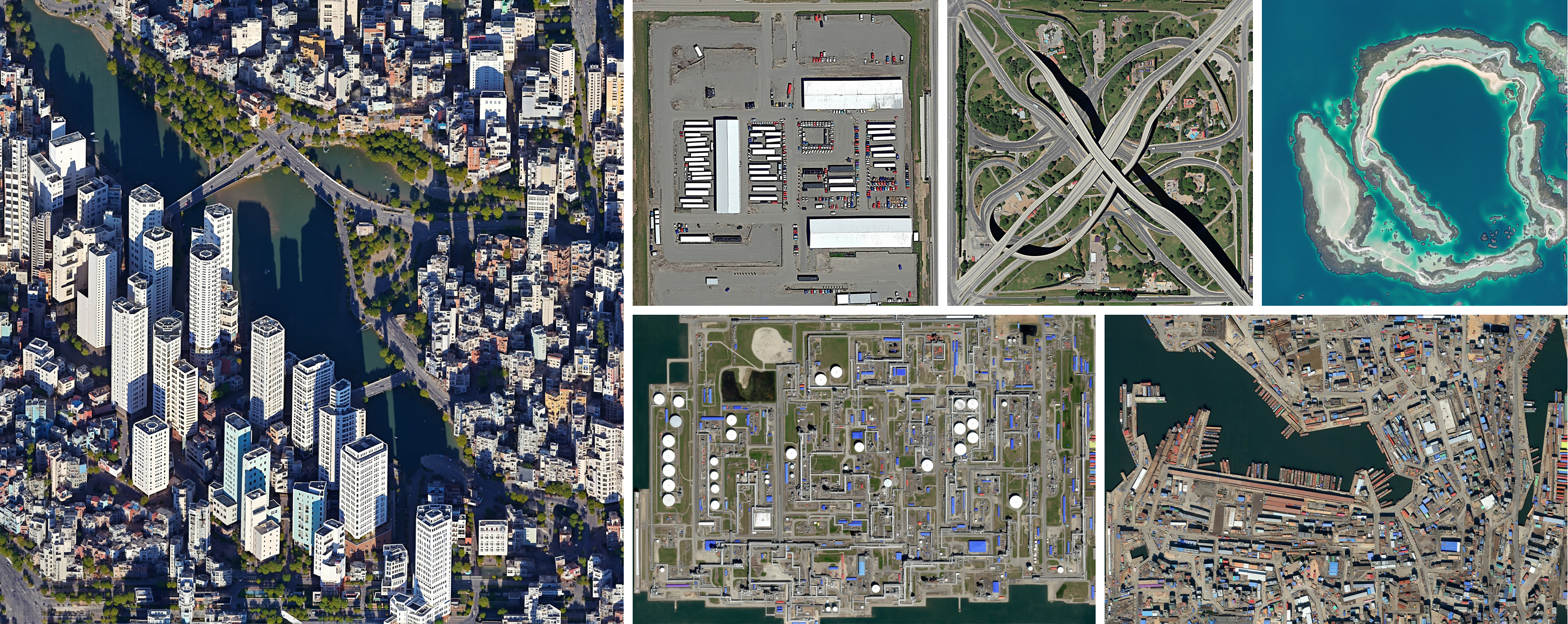}
    \caption{Representative high-resolution samples generated by \method{}. The large left panel shows a $2560^2$ urban waterfront; the upper-right panels show a $1536^2$ bus depot, a $2048^2$ highway interchange, and a $2560^2$ coral-reef lagoon; the lower-right panels show a $3072{\times}2048$ coastal refinery and shipyard. Without resolution-specific training, the resulting images retain broad layouts, elongated roads, bridges, and docks, dense small objects, and repeated transport and industrial structures.}
    \label{fig:teaser}
\end{figure*}

For DiTs, direct inference poses both positional and attention extrapolation challenges.
Rotary position embedding (RoPE) encodes row and column offsets by rotating Q/K channel pairs at axis-specific frequencies \cite{su2024roformer}; larger canvases expose these rotations to unseen spatial offsets.
This has motivated inference-time adaptations: Position Interpolation (PI) compresses position indices, NTK-aware scaling adjusts the RoPE base, and YaRN applies frequency-dependent interpolation \cite{chen2023extendingcontextwindowlarge,peng2024yarnefficientcontextwindow}.
Alongside broader advances in deep learning \cite{rombach2022ldm,gao2026neuro}, recent approaches make RoPE correction timestep-adaptive, as in \sharpbase{} \cite{zhao2026sharpspectrumawarehighlydynamicadaptation}, or combine positional extrapolation with attention control, as in UltraImage and \segabase{} \cite{zhao2025ultraimagerethinkingresolutionextrapolation,rajabi2026segaspectralenergyguidedattention}.
Despite these advances, existing methods still apply positional rules across the full RoPE pair set without distinguishing Q/K activity and provide no explicit structure-conditioned regional K/V control.

This activity-agnostic positional control and attention allocation without explicit regional control poorly fit remote-sensing scenes combining dense repeated structures, elongated geometry, and sparse backgrounds.
RoPE pairs contribute unequally to Q/K interactions, yet existing all-pair correction does not distinguish pair activity when allocating positional control.
Local structures also vary in orientation, while regional content differs sharply in structural complexity.
Consequently, this mismatch may weaken repeated layouts, deform elongated structures, and under-emphasize dense regions.

Building on this view, we propose \method, a training-free selective positional controller that follows positional activity and emerging structure across axes and regions.
Activity-Guided Pair-Bank Selection uses Q/K activity to identify a compact bank of active RoPE pairs.
Within this bank, Frequency Blend partially restores pretrained phase behavior, while Regional Axis Gain converts evolving image-token structure into bounded modulation along the height and width axes that follows local directional geometry.
Finally, Blockwise Relevance-Uncertainty Routing performs region-wise reweighting of image-token K/V using shape-conditioned relevance and heterogeneity to emphasize structurally demanding regions.
Figure~\ref{fig:teaser} shows representative \method{} results.

Across six high-resolution generation settings spanning $1536{\times}1536$ to $2560{\times}2560$ (2.4--6.6 megapixels), \method{} achieves state-of-the-art CLIP, Aesthetic, and HPSv2 performance, with increasingly pronounced gains at higher target resolutions.
Our contributions are as follows:

\begin{itemize}
\item We identify how activity-agnostic positional control and attention allocation without explicit regional control conflict with unequal RoPE-pair activity, varying local orientations, and uneven regional content in high-resolution remote-sensing scenes.
\item We propose \method{} to address this mismatch by selecting a stable active-pair bank, performing frequency blending and local-geometry-aware Q/K modulation within the bank, and reweighting image-token K/V according to regional relevance and structural variation.
\end{itemize}

\section{Related Work}

\paragraph{Remote-sensing text-to-image generation.}
Remote-sensing text-to-image generation maps textual descriptions to overhead scenes in which broad land-cover layouts must coexist with dense, repeated, and often elongated local structures \cite{gao2025sam,li2026ovrs,zhao2025rli}.
Most existing systems adapt U-Net-based latent diffusion models with remote-sensing image--text data, improving domain semantics and visual fidelity \cite{rombach2022ldm,khanna2024diffusionsat,luo2024mmmrs,liu2025text2earth}.
DiTs provide a scalable alternative that models global spatial interactions through self-attention.
Generating larger remote-sensing images is important for representing wide-area organization and fine structures within the same scene.
Directly extending either architecture through resolution-specific high-resolution training, however, requires substantial computation.
This motivates training-free high-resolution synthesis from a fixed remote-sensing DiT.

\paragraph{Training-free high-resolution synthesis.}
Training-free methods extend pretrained models beyond their native resolution by modifying spatial composition, internal features, or the sampling trajectory.
Patch- and window-based approaches coordinate overlapping denoising regions, trading full-canvas computation for an explicit global--local consistency problem \cite{bartal2023multidiffusion,lee2023syncdiffusion,lin2024accdiffusion,hajiali2024elasticdiffusion}.
Feature- and frequency-based approaches alter receptive fields, skip features, or spectral responses, but many rely on U-Net-specific feature hierarchies \cite{he2024scalecrafter,du2024demofusion,zhang2024hidiffusion,huang2024fouriscale,kim2025diffusehigh}.
A more architecture-agnostic line uses guidance to coordinate flow or denoising trajectories across scales without retraining \cite{bu2025hiflowtrainingfreehighresolutionimage,du2024imaxmaximizeresolutionpotential,koh2025scalediffhigherresolutionimagesynthesis}.
Although such guidance is applicable to DiTs, it acts on the sampling trajectory rather than directly correcting the out-of-range positions exposed by larger token grids.
This distinct failure mode motivates positional extrapolation.

\paragraph{RoPE-based positional extrapolation.}
RoPE extrapolation has been widely studied for extending context windows in language models.
PI uniformly compresses position indices, NTK-aware changes the RoPE base, and YaRN interpolates different frequency bands \cite{chen2023extendingcontextwindowlarge,peng2024yarnefficientcontextwindow,liu2024scalinglawsropebasedextrapolation}.
When transferred to image DiTs, these static rules do not account for the evolving requirements of diffusion denoising.
\sharpbase{} addresses this limitation by coupling dynamic RoPE scaling to the spectral progression of remote-sensing generation \cite{zhao2026sharpspectrumawarehighlydynamicadaptation}.
Other methods connect positional correction with attention behavior: UltraImage corrects dominant-frequency periodicity and attention dilution, whereas \segabase{} uses latent spectral energy to adapt attention across RoPE components \cite{zhao2025ultraimagerethinkingresolutionextrapolation,rajabi2026segaspectralenergyguidedattention}.
Despite these advances, existing methods do not distinguish RoPE pairs by their activity in Q/K interactions, while attention control does not explicitly distinguish image regions by structural characteristics, limiting adaptation to the spatial heterogeneity of remote-sensing scenes.
\method{} addresses this limitation through selective, structure-aware positional and attention control.

\section{Method}

\begin{figure*}[!t]
    \centering
    \includegraphics[width=\textwidth]{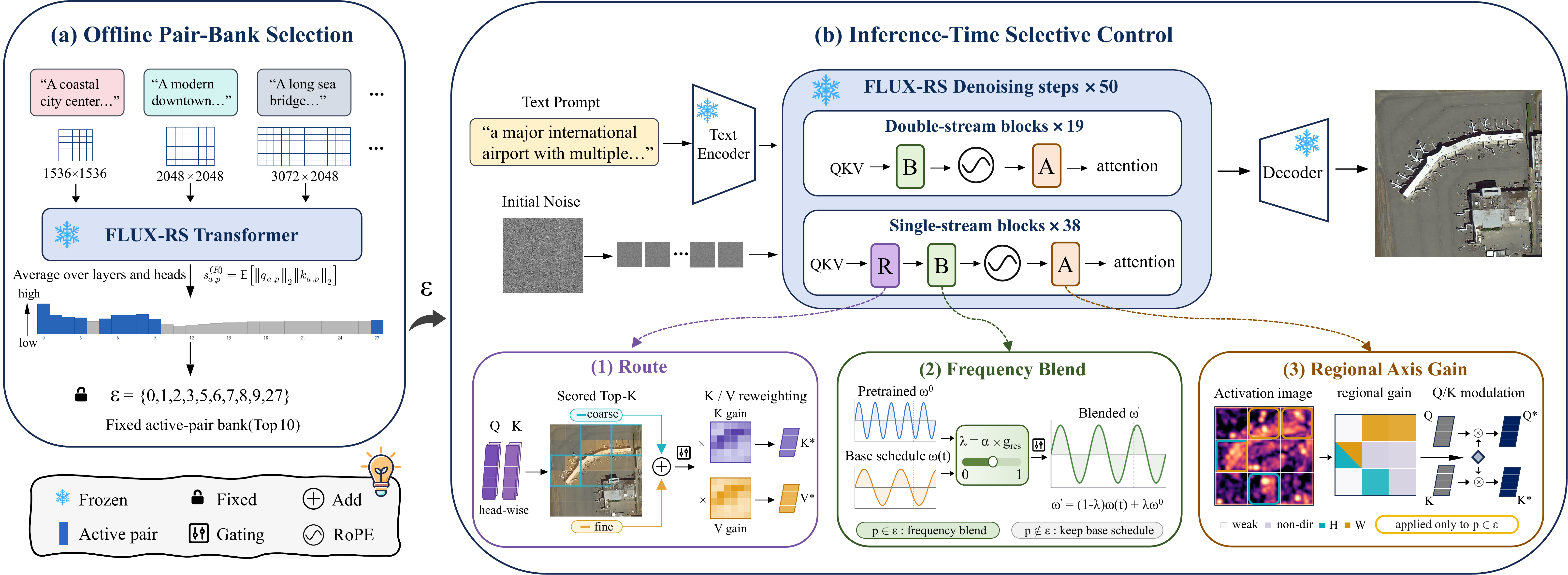}
    \caption{Overview of \method{}.
    (a) Offline rotation-invariant Q/K activity, aggregated across multiple prompts and resolutions, yields the fixed Top-10 RoPE pair bank $\mathcal E$.
    (b) The frozen denoiser applies
    (1) Route, independently of $\mathcal E$, to merge head-wise fine and coarse selections into distinct K/V gains in single-stream blocks;
    (2) Frequency Blend to interpolate base and pretrained RoPE frequencies; and
    (3) Regional Axis Gain to derive separate regional height and width gains, each shared between Q and K.
    The latter two operate in both block types only on $\mathcal E$; all other pairs retain the base schedule and unit gain.}
    \label{fig:method_overview}
\end{figure*}

\method{} is built on the insight that high-resolution positional and attention control should account for unequal RoPE-pair activity and heterogeneous image structure.
It first identifies a compact bank of consistently active RoPE pairs, then performs frequency blending and structure-aware modulation along the height and width axes within the bank, while reallocating image-token attention according to regional content.
The overall pipeline is illustrated in Figure~\ref{fig:method_overview}.

\begin{figure}[!t]
    \centering
    \includegraphics[width=\columnwidth]{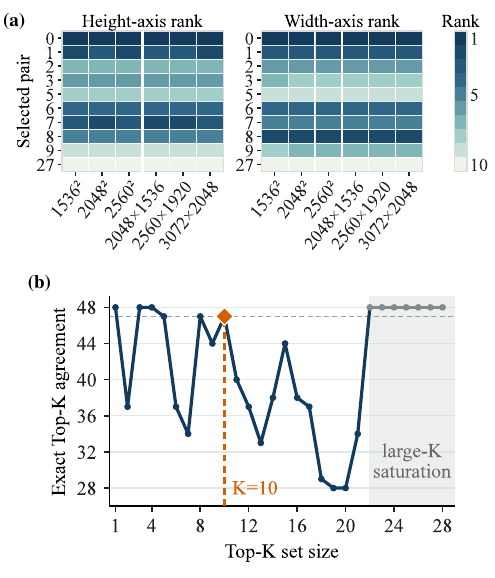}
    \caption{Q/K pair-bank stability analysis. (a) Selected-pair ranks on the main prompt set across six target resolutions and both spatial axes. (b) Pair-bank stability across prompt sources, measured by exact Top-$K$ agreement over $4$ sources $\times$ $6$ target resolutions $\times$ $2$ axes ($48$ conditions).}
    \label{fig:qk-analysis}
\end{figure}

\subsection{Activity-Guided Pair-Bank Selection}

Existing RoPE extrapolation rules do not distinguish spatial pairs by their Q/K activity, even though the corresponding channels contribute unequally to positional interactions.
We therefore ask whether a compact group of pairs remains consistently more active across resolutions, spatial axes, and prompt sources.
Each FLUX attention head allocates 56 RoPE channels to each spatial axis, forming 28 two-channel pairs for height and width, respectively.
Because the RoPE rotation preserves each pair's norm, the product of the corresponding Q/K subvector norms gives a rotation-invariant upper bound on the magnitude of its interaction.
For axis $a\in\{h,w\}$, pair $p\in\{0,\ldots,27\}$, and reference resolution $R$, we define the pre-RoPE activity score
\begin{equation}
s^{(R)}_{a,p} =
\mathbb{E}\!\left[\|q_{a,p}\|_2\|k_{a,p}\|_2\right].
\end{equation}
Here $q_{a,p}$ and $k_{a,p}$ are the corresponding two-channel subvectors, and the expectation is taken over all image-token Q/K traces collected from the reference runs at resolution $R$.
Since raw scores vary with axis and resolution, we rank pairs within each $(a,R)$ condition and aggregate their ranks.
Figure~\ref{fig:qk-analysis}(a) shows that the same compact group remains highly active across all six target resolutions and both axes.
Using the main-set ranking as a fixed reference, we measure exact Top-$K$ agreement on four external prompt sources.
Figure~\ref{fig:qk-analysis}(b) shows high agreement for the selected bank as well as for very small and near-full banks.
However, very small banks omit some consistently active pairs, whereas near-full banks benefit from set saturation and include weak, condition-sensitive pairs.
The selected compact bank covers the dominant active pairs without entering this unstable lower-ranked tail.
We therefore retain the Top-10 bank as $\mathcal E$, selected from model-internal Q/K traces rather than evaluation metrics and fixed across prompts, resolutions, and seeds.

\subsection{Selective Positional Adaptation}

Within the selected bank, \method{} performs two forms of positional adaptation: Frequency Blend calibrates RoPE phase behavior, while Regional Axis Gain adapts Q/K responses to local directional geometry.

\paragraph{Frequency Blend.}
The base extrapolation schedule supports positional extrapolation over the enlarged token grid, but retaining it completely can leave a phase mismatch relative to pretrained RoPE behavior.
Conversely, fully restoring the pretrained frequencies would weaken the positional promotion required by the enlarged canvas.
We therefore use a bounded interpolation between the base schedule and pretrained frequencies within $\mathcal E$.
Let $\omega_{a,p}(t)$ denote the base schedule's spatial RoPE frequency at denoising timestep $t$, and let $\omega^0_p$ be the pretrained frequency.
\begin{equation}
\omega'_{a,p}(t) =
\begin{cases}
(1-\alpha g_{\mathrm{res}})\omega_{a,p}(t)
+\alpha g_{\mathrm{res}}\omega^0_p,
& p\in\mathcal E,\\
\omega_{a,p}(t),
& p\notin\mathcal E,
\end{cases}.
\end{equation}
Here $\alpha$ sets the maximum pull-back strength, while $g_{\mathrm{res}}$ is zero at the pretraining resolution and grows with extrapolation scale.
Unselected spatial pairs and text-related RoPE channels retain the base schedule.

\begin{figure}[!t]
    \centering
    \includegraphics[width=\columnwidth]{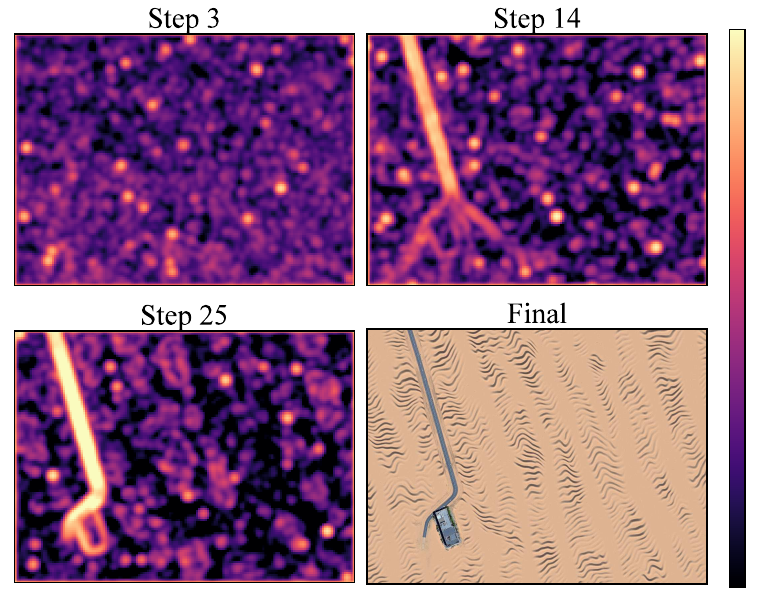}
    \caption{Spatial activation evolution at $2560{\times}1920$. Intermediate image-token responses progressively reveal the road and nearby buildings during denoising.}
    \label{fig:axis-activation}
\end{figure}

\paragraph{Regional Axis Gain.}
After Frequency Blend calibrates the frequencies in $\mathcal E$, Regional Axis Gain further modulates the selected post-RoPE Q/K responses according to local directional geometry.
Remote-sensing scenes often combine elongated structures whose dominant directions differ across regions.
Treating the height and width axes identically would ignore this directional information, whereas imposing one axis preference across the entire image would misrepresent regions with other orientations.
This calls for region-specific modulation of the two spatial axes, guided by cues that emerge with the image content during denoising.
At block $\ell$ and timestep $t$, we arrange the channel-wise mean absolute image-token activations by token position into a 2-D map $A_{\ell,t}$ and inspect its spatial variation throughout denoising.
Figure~\ref{fig:axis-activation} visualizes this variation, averaged across blocks for clarity.
The response is diffuse at Step~3, whereas by Steps~14 and~25 it follows the road and nearby buildings.
These evolving activations thus provide the regional geometric cue used by Regional Axis Gain.

During inference, the controller extracts the same cue independently at every Transformer block and pools $A_{\ell,t}$ into a fixed regional grid.
Within each region $r$, Sobel and Laplacian responses provide normalized anisotropy $\bar\rho_r$, orientation $\theta_r$, detail $d_r$, sharpness $\lambda_r$, and occupancy $o_r$.
The occupancy cue and its normalized contrast define a structural gate $s_r$.
Rather than assigning an independent gain to every selected pair, we partition $\mathcal E$ into four groups, $\{0,1\}$, $\{2,3,5\}$, $\{6,7,8,9\}$, and $\{27\}$, and share the regional response within each group.

We first determine how strongly each region and group should be modulated.
A fixed non-learned map converts the regional cues into a base gain,
\begin{equation}
m_{r,g}=1+s_r\,\phi_g(\bar\rho_r,d_r,\lambda_r,t).
\end{equation}
Here $m_{r,g}=1$ leaves the group unchanged, while $s_r$ suppresses modulation in regions without reliable structure and $\phi_g$ combines the normalized geometry cues.
Because the activation geometry is diffuse early in denoising, we apply a temporal gate to gradually introduce this response and control its overall strength, producing $\hat m_{r,g}$.
For group $\{27\}$, only the magnitude based on detail and sharpness is delayed; its directional factor remains active throughout denoising.

After setting the modulation magnitude, we use regional orientation to distribute it asymmetrically between height and width.
We define the signed orientation contrast
\begin{equation}
\delta_r = \bar\rho_r\cos(2\theta_r).
\end{equation}
The two factors serve complementary roles.
$\bar\rho_r$ determines whether a region has a reliable dominant axis; it drives $\delta_r$ toward zero in isotropic regions, yielding nearly identical height and width gains.
When a dominant axis exists, $\cos(2\theta_r)$ determines which axis is favored: its value is unchanged by a $180^\circ$ rotation and reverses sign between orthogonal structures.
The corresponding raw height and width gains are
\begin{equation}
\sigma^{a,\mathrm{raw}}_{r,g} =
\begin{cases}
\operatorname{clip}_g\!\left[\hat m_{r,g}(1+\eta_g\delta_r)\right], & a=w,\\
\operatorname{clip}_g\!\left[\hat m_{r,g}(1-\eta_g\delta_r)\right], & a=h.
\end{cases},
\end{equation}
where $\eta_g$ controls the directional contrast for group $g$ and $\operatorname{clip}_g$ prevents excessive modulation.
An EMA applied independently along each axis then smooths changes across successive blocks, producing the stabilized gain $\sigma^a_{r,g}$.
For image token $i$, this region- and axis-dependent gain modulates the selected post-RoPE Q/K subspaces:
\begin{equation}
\begin{bmatrix}
\widetilde q\\
\widetilde k
\end{bmatrix}_{i,a,p}
=
\left(\sigma^a_{r(i),g(p)}\right)^{\xi}
\begin{bmatrix}
q^{\mathrm{rope}}\\
k^{\mathrm{rope}}
\end{bmatrix}_{i,a,p}.
\end{equation}
Here $r(i)$ maps image token $i$ to its pooled region, $g(p)$ maps pair $p$ to its group, and the exponent $\xi$ limits the modulation; pairs outside $\mathcal E$ remain unchanged.

\newcommand{\MainResultsTable}{%
\begin{table*}[!t]
\centering
{
\small
\setlength{\tabcolsep}{1mm}
\begin{tabular*}{\textwidth}{@{\extracolsep{\fill}}lccccccccc@{}}
\toprule
Method & \multicolumn{3}{c}{$1536{\times}1536$} & \multicolumn{3}{c}{$2048{\times}2048$} & \multicolumn{3}{c}{$2560{\times}2560$} \\
\cmidrule(lr){2-4}\cmidrule(lr){5-7}\cmidrule(lr){8-10}
& CLIP$\uparrow$ & Aesthetic$\uparrow$ & HPSv2$\uparrow$
& CLIP$\uparrow$ & Aesthetic$\uparrow$ & HPSv2$\uparrow$
& CLIP$\uparrow$ & Aesthetic$\uparrow$ & HPSv2$\uparrow$ \\
\midrule
RS-FLUX & 31.75 & 5.10 & 0.2544 & 30.65 & 4.89 & 0.2459 & 23.77 & 4.36 & 0.2189 \\
\midrule
HiFlow & 31.90 & 4.90 & 0.2502 & 32.06 & 4.99 & 0.2520 & \underline{32.07} & 5.03 & 0.2523 \\
I-Max & 31.32 & 4.73 & 0.2526 & 31.36 & 4.75 & 0.2477 & 31.05 & 4.76 & 0.2551 \\
ScaleDiff & 31.97 & 4.89 & 0.2561 & 31.84 & 4.96 & 0.2586 & 31.37 & \underline{5.12} & \underline{0.2587} \\
\midrule
PI & 25.20 & 4.40 & 0.2167 & 23.65 & 4.41 & 0.2108 & 21.76 & 4.31 & 0.2061 \\
NTK-aware & 30.96 & 4.93 & 0.2470 & 29.79 & 4.76 & 0.2355 & 25.11 & 4.35 & 0.2160 \\
YaRN & 32.94 & 5.08 & 0.2627 & 31.58 & 5.04 & 0.2554 & 28.63 & 4.84 & 0.2322 \\
UltraImage & 32.31 & 4.91 & 0.2580 & \underline{32.20} & 4.90 & 0.2531 & 31.74 & 4.85 & 0.2513 \\
\segabase{} & 32.91 & 5.01 & 0.2576 & 31.57 & 5.02 & 0.2530 & 29.67 & 4.72 & 0.2371 \\
\sharpbase{} & \underline{33.14} & \underline{5.16} & \underline{0.2651} & \underline{32.20} & \underline{5.14} & \underline{0.2638} & 30.46 & 4.98 & 0.2461 \\
\method{} & \textbf{33.57} & \textbf{5.26} & \textbf{0.2721} & \textbf{33.27} & \textbf{5.29} & \textbf{0.2705} & \textbf{32.33} & \textbf{5.22} & \textbf{0.2605} \\
\bottomrule
\end{tabular*}

\begin{tabular*}{\textwidth}{@{\extracolsep{\fill}}lccccccccc@{}}
Method & \multicolumn{3}{c}{$2048{\times}1536$} & \multicolumn{3}{c}{$2560{\times}1920$} & \multicolumn{3}{c}{$3072{\times}2048$} \\
\cmidrule(lr){2-4}\cmidrule(lr){5-7}\cmidrule(lr){8-10}
& CLIP$\uparrow$ & Aesthetic$\uparrow$ & HPSv2$\uparrow$
& CLIP$\uparrow$ & Aesthetic$\uparrow$ & HPSv2$\uparrow$
& CLIP$\uparrow$ & Aesthetic$\uparrow$ & HPSv2$\uparrow$ \\
\midrule
RS-FLUX & 29.70 & 4.99 & 0.2449 & 25.83 & 4.48 & 0.2239 & 25.04 & 4.18 & 0.2185 \\
\midrule
HiFlow & 31.26 & 4.96 & 0.2504 & 31.43 & 5.02 & 0.2501 & \underline{31.13} & 5.03 & 0.2499 \\
I-Max & 31.18 & 4.84 & 0.2507 & 30.57 & 4.81 & 0.2437 & 30.69 & 5.04 & 0.2497 \\
ScaleDiff & 31.87 & 4.93 & 0.2549 & 31.18 & \underline{5.19} & \underline{0.2591} & 31.05 & \underline{5.21} & \underline{0.2567} \\
\midrule
PI & 23.99 & 4.29 & 0.2154 & 22.30 & 4.33 & 0.2184 & 22.11 & 4.29 & 0.2190 \\
NTK-aware & 29.03 & 4.78 & 0.2357 & 25.73 & 4.37 & 0.2207 & 24.40 & 4.11 & 0.2165 \\
YaRN & 32.41 & 5.01 & 0.2539 & 30.52 & 4.97 & 0.2427 & 28.05 & 4.79 & 0.2322 \\
UltraImage & 32.01 & 4.86 & 0.2529 & \underline{31.93} & 4.85 & 0.2503 & 30.97 & 4.83 & 0.2496 \\
\segabase{} & 31.88 & 4.93 & 0.2502 & 29.49 & 4.88 & 0.2383 & 28.83 & 4.88 & 0.2356 \\
\sharpbase{} & \underline{32.67} & \underline{5.09} & \underline{0.2591} & 31.41 & 5.16 & 0.2517 & 29.45 & 5.02 & 0.2424 \\
\method{} & \textbf{33.28} & \textbf{5.13} & \textbf{0.2652} & \textbf{32.72} & \textbf{5.41} & \textbf{0.2625} & \textbf{32.21} & \textbf{5.23} & \textbf{0.2569} \\
\bottomrule
\end{tabular*}
}
\caption{Main prompt-set comparison. Best and second-best results are indicated by boldface and underlining, respectively.}
\label{tab:main}
\end{table*}
}

\subsection{Blockwise Relevance-Uncertainty Routing}

Selective positional adaptation calibrates Q/K geometry, but as the high-resolution token grid rapidly expands, broad homogeneous regions that require little additional emphasis can dilute K/V support for small object clusters and fine boundaries.
We retain every token while increasing K/V support for regions with high query relevance or structural variation.
This targeted emphasis preserves localized structures as the number of competing keys grows.
Applying regional K/V reweighting in FLUX's double-stream stage would bias cross-modal attention toward selected image regions while text--image alignment is still being established.
We therefore defer routing to the single-stream stage, where fused multimodal features guide regional scores that reweight only image-token K/V.

For scale $s$ in a fixed two-scale set $\mathcal S$ containing fine and coarse tilings, tile index $b$, and head $h$, let $\bar q_h$ be the mean normalized pre-RoPE image query and $\bar k^{(s)}_{b,h}$ the corresponding tile-mean key.
We score each tile by
\begin{equation}
r^{(s)}_{b,h} =
\frac{\left\langle \bar q_h,\bar k^{(s)}_{b,h}\right\rangle}{\sqrt d}
\,+\,
\beta\,z\!\left(u^{(s)}_{b,h}\right).
\end{equation}
Here $d$ is the head dimension, $u^{(s)}_{b,h}$ is the root-mean key variance within tile $b$, and $z(\cdot)$ standardizes this uncertainty per sample and head.
The first term measures alignment with the global image query.
The second, weighted by $\beta$, serves as an uncertainty term that promotes structurally heterogeneous tiles that mean relevance alone may overlook.
Each head selects its Top-$K_s$ tiles and expands them into binary token masks $m^{(s)}_{i,h}$.
Standard attention already depends on content; our masks add explicit regional K/V control. The selected keys and values are then reweighted separately:
\begin{gather}
\tilde k_{i,h} =
k_{i,h}\!\left[
1+g_{\mathrm{shape}}(t)
\sum_s \kappa_s m^{(s)}_{i,h}
\right],\\
\tilde v_{i,h} =
v_{i,h}\!\left[
1+g_{\mathrm{shape}}(t)
\sum_s \gamma_s m^{(s)}_{i,h}
\right].
\end{gather}
The fine scale captures local objects and textures, whereas the coarse scale covers broader spatial structure; their masks are combined through the fixed K/V strengths $\kappa_s$ and $\gamma_s$.
Additionally, because rectangular targets are more sensitive to unequal axis-wise scaling, we apply a delayed linear gate.

\section{Experiments}

\MainResultsTable

\subsection{Experimental Setup}

\paragraph{Datasets.}
We evaluate on \sharpbase{}'s GPT-5.4-synthesized main prompt set and four external sources, each with 100 prompts.
The external sets are sourced from NWPU-Captions, RSITMD, Git-10M, and ChatEarthNet and use source-appropriate caption filtering described in the supplementary material \cite{cheng2022nwpucaptions,yuan2022rsitmd,liu2025text2earth,yuan2025chatearthnet}.
All sets use $1536^2$, $2048^2$, $2560^2$, $2048{\times}1536$, $2560{\times}1920$, and $3072{\times}2048$ high-resolution targets.

\paragraph{Baselines.}
We compare \method{} with RS-FLUX (the base model for \sharpbase{}), the multi-stage guidance methods HiFlow, I-Max, and ScaleDiff, and the direct-inference methods PI, NTK-aware, YaRN, UltraImage, \segabase{}, and \sharpbase{}.

\paragraph{Evaluation.}
We report CLIP \cite{radford2021clip}, aesthetic score, and HPSv2 \cite{wu2023hpsv2} as the primary metrics; the supplementary material provides VLM-based assessment and ImageReward \cite{xu2023imagereward} as auxiliary evaluations.
The full method comparison uses the main set; for cross-dataset generalization, we compare \method{} with \sharpbase{} on all four external prompt sources without source-specific retuning.

\paragraph{Implementation details.}
Unless otherwise stated, all comparisons use 50 denoising steps, guidance scale 3.5, and seed 42.
\method{} fixes the Top-10 pair bank and sets frequency-blend strength $\alpha=0.45$ and routing uncertainty weight $\beta=0.5$.
Coefficients were set on the main prompts and then fixed across resolutions, schedules, and external sources; bank recovery uses disjoint prompts.
It adds 7.0\% runtime overhead and at most 2.05 MiB peak allocated memory. Full coefficients and resolution-wise timing are provided in the supplementary material; Section~H details the bank-calibration protocol and cost.

\subsection{Experimental Results}

\paragraph{Quantitative analysis.}
Table~\ref{tab:main} compares base generation, multi-stage guidance, and direct-inference methods over six square and rectangular high-resolution targets.
\method{} achieves state-of-the-art performance across CLIP, Aesthetic, and HPSv2.
The advantage of \method{} over \sharpbase{} grows with stronger resolution extrapolation: larger positional offsets and more competing keys amplify phase mismatch and regional attention dilution.

\begin{figure}[!t]
    \centering
    \includegraphics[width=\columnwidth]{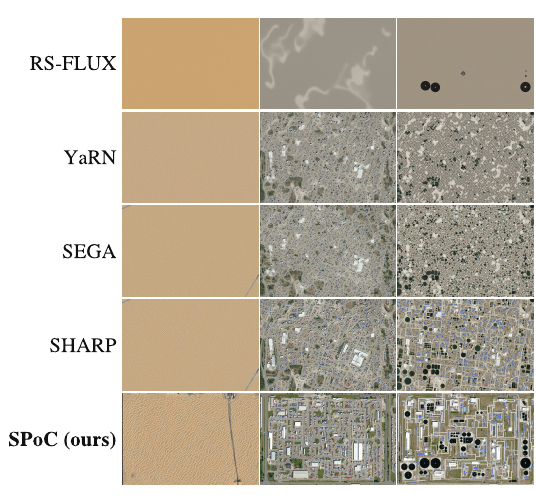}
    \caption{Qualitative comparison at $3072{\times}2048$. Columns show, from left to right, a highway running through a desert, a logistics park, and a water-treatment plant. Best viewed when zoomed in.}
    \label{fig:qualitative}
\end{figure}

\paragraph{Qualitative analysis.}
Figure~\ref{fig:qualitative} visualizes the same high-extrapolation setting from the main comparison.
For qualitative inspection, we compare representative direct-inference baselines only, avoiding visually different outputs from multi-stage refinement pipelines.
At $3072{\times}2048$, \method{} better preserves facility layout, elongated infrastructure, and repeated small objects, whereas representative baselines show weaker organization or repetitive clutter.
However, this behavior is not beneficial in every scene: the failure cases in the supplementary material show that, in disaster scenarios, \method{} may over-preserve boundaries and transport corridors that should instead be damaged or disrupted.

\paragraph{Generalization and compatibility.}
Table~\ref{tab:schedule-compatibility} tests \method{} on PI, NTK-aware, and YaRN without schedule-specific changes.
Consistent gains across all three metrics demonstrate compatibility with different positional schedules beyond \sharpbase{}'s dynamic schedule.
Table~\ref{tab:cross-dataset} demonstrates cross-dataset generalization: a fixed configuration improves all metrics on four external prompt sources.
The supplementary material shows multi-seed stability and effective transfer to natural-image generation.

\begin{center}
\begin{minipage}{\columnwidth}
\centering
{
\small
\setlength{\tabcolsep}{1.1pt}
\begin{tabular*}{\columnwidth}{@{\extracolsep{\fill}}lcccccc@{}}
\toprule
& \multicolumn{2}{c}{CLIP} & \multicolumn{2}{c}{Aesthetic} & \multicolumn{2}{c}{HPSv2} \\
\cmidrule(lr){2-3}\cmidrule(lr){4-5}\cmidrule(l){6-7}
Schedule & \multicolumn{1}{c}{Base} & \multicolumn{1}{c}{$\Delta$} & \multicolumn{1}{c}{Base} & \multicolumn{1}{c}{$\Delta$} & \multicolumn{1}{c}{Base} & \multicolumn{1}{c}{$\Delta$} \\
\midrule
PI & 23.17 & +2.45 & 4.34 & +0.11 & 0.2144 & +0.0066 \\
NTK-aware & 27.50 & +2.21 & 4.55 & +0.09 & 0.2286 & +0.0088 \\
YaRN & 30.69 & +2.25 & 4.95 & +0.27 & 0.2465 & +0.0173 \\
\bottomrule
\end{tabular*}
}
\captionof{table}{Compatibility with alternative positional schedules. Scores are averaged over the main prompt set and six target resolutions; Base denotes each unmodified schedule, and $\Delta$ is the gain from adding \method{}.}
\label{tab:schedule-compatibility}
\end{minipage}
\end{center}

\begin{center}
\begin{minipage}{\columnwidth}
\centering
{
\small
\setlength{\tabcolsep}{1.1pt}
\begin{tabular*}{\columnwidth}{@{\extracolsep{\fill}}lcccccc@{}}
\toprule
& \multicolumn{2}{c}{CLIP} & \multicolumn{2}{c}{Aesthetic} & \multicolumn{2}{c}{HPSv2} \\
\cmidrule(lr){2-3}\cmidrule(lr){4-5}\cmidrule(l){6-7}
Dataset & \multicolumn{1}{c}{\sharpbase{}} & \multicolumn{1}{c}{$\Delta$} & \multicolumn{1}{c}{\sharpbase{}} & \multicolumn{1}{c}{$\Delta$} & \multicolumn{1}{c}{\sharpbase{}} & \multicolumn{1}{c}{$\Delta$} \\
\midrule
NWPU-Captions & 31.17 & +1.13 & 4.94 & +0.16 & 0.2530 & +0.0101 \\
RSITMD & 31.78 & +0.88 & 4.97 & +0.13 & 0.2596 & +0.0100 \\
Git-10M & 28.53 & +1.44 & 4.76 & +0.24 & 0.2369 & +0.0108 \\
ChatEarthNet & 30.11 & +1.18 & 4.78 & +0.15 & 0.2382 & +0.0115 \\
\bottomrule
\end{tabular*}
}
\captionof{table}{Cross-dataset results on four external prompt sets and six target resolutions; $\Delta$ is the gain from adding \method{}.}
\label{tab:cross-dataset}
\end{minipage}
\end{center}

\subsection{Ablation Experiments}

\paragraph{Component interactions.}
Table~\ref{tab:component-ablation} shows complementary gains from Blend, Axis, and Route: each improves the overall metric profile over \sharpbase{}, pairwise combinations strengthen performance, and the full configuration gives the best overall balance.
At the positional level, Blend partially restores pretrained phase behavior within the selected active-pair bank while retaining the base high-resolution schedule elsewhere, whereas Axis adapts the resulting post-RoPE Q/K responses to local geometry along the height and width axes, helping preserve directional structures such as roads and boundaries.
Together, they form the selective positional adaptation pipeline; because Axis changes feature magnitudes, it slightly limits the Aesthetic gain.
At the attention level, Route reallocates K/V support toward relevant, heterogeneous regions to reinforce dense objects and local detail.

\begin{center}
\begin{minipage}{\columnwidth}
\centering
{
\small
\setlength{\tabcolsep}{1mm}
\begin{tabular*}{\columnwidth}{@{\extracolsep{\fill}}cccccc@{}}
\toprule
Blend & Axis & Route & CLIP$\uparrow$ & Aesthetic$\uparrow$ & HPSv2$\uparrow$ \\
\midrule
 & & & 31.55 & 5.09 & 0.2547 \\
\checkmark & & & 32.24 & 5.21 & 0.2605 \\
 & \checkmark & & 32.31 & 5.08 & 0.2591 \\
 & & \checkmark & 31.93 & 5.15 & 0.2574 \\
\checkmark & \checkmark & & 32.87 & 5.22 & 0.2642 \\
\checkmark & & \checkmark & 32.36 & \textbf{5.27} & 0.2616 \\
 & \checkmark & \checkmark & 32.46 & 5.13 & 0.2608 \\
\checkmark & \checkmark & \checkmark & \textbf{32.90} & 5.26 & \textbf{0.2646} \\
\bottomrule
\end{tabular*}
}
\captionof{table}{Component ablation averaged over the main prompt set and six target resolutions. $\checkmark$ indicates enabled components; the blank row is \sharpbase{}.}
\label{tab:component-ablation}
\end{minipage}
\end{center}

\paragraph{Design choices.}
Table~\ref{tab:design-ablation}(a) shows that Top-10 achieves the best results by balancing active-pair coverage and intervention selectivity.
Top-4 and Top-8 omit consistently active pairs, leaving insufficient positional control over dominant Q/K interactions, whereas Top-22 and All-28 extend adaptation into the weak, condition-sensitive tail, making the positional intervention overly broad.
Panel (b) shows that $\alpha=0.45$ gives the best overall balance.
At $\alpha=0.30$, insufficient pull-back leaves residual phase mismatch; at $\alpha=0.60$, excessive pull-back weakens the positional promotion required for enlarged spatial offsets.
Panel (c) confirms Axis-aware as the best control.
Blend-only lacks local geometric adaptation, while Shared-axis captures structural strength but applies the same gain to both axes; Axis-aware separates height and width responses to preserve directional information.

\begin{center}
\begin{minipage}{\columnwidth}
\centering
{
\small
\setlength{\tabcolsep}{1mm}
\begin{tabular*}{\columnwidth}{@{\extracolsep{\fill}}lccc@{}}
\toprule
Variant & CLIP$\uparrow$ & Aesthetic$\uparrow$ & HPSv2$\uparrow$ \\
\midrule
\multicolumn{4}{l}{\textit{(a) Bank size}} \\
Top-4 & 31.08 & 5.00 & 0.2501 \\
Top-8 & 31.68 & 5.07 & 0.2541 \\
Top-10 & \textbf{32.43} & \textbf{5.22} & \textbf{0.2597} \\
Top-22 & 31.70 & 5.10 & 0.2564 \\
All-28 & 30.77 & 4.70 & 0.2553 \\
\midrule
\multicolumn{4}{l}{\textit{(b) Blend strength}} \\
$\alpha=0.30$ & 31.31 & 5.15 & 0.2536 \\
$\alpha=0.45$ & \textbf{31.61} & 5.18 & \textbf{0.2550} \\
$\alpha=0.60$ & 31.34 & \textbf{5.21} & 0.2545 \\
\midrule
\multicolumn{4}{l}{\textit{(c) Axis control}} \\
Blend-only & 31.61 & 5.18 & 0.2550 \\
Shared-axis & 31.90 & 5.19 & 0.2584 \\
Axis-aware & \textbf{32.43} & \textbf{5.22} & \textbf{0.2597} \\
\bottomrule
\end{tabular*}
}
\captionof{table}{Design ablations averaged over two resolutions: $3072{\times}2048$ and $2560^2$. Bold marks the best result.}
\label{tab:design-ablation}
\end{minipage}
\end{center}

\section{Limitations}

Current downstream validation covers only synthetic-to-real scene classification; its effectiveness for detection and segmentation remains untested.
Cross-model evaluation is limited to FLUX and Qwen; broader architectural generalization remains untested.

\section{Conclusion}

We introduced \method, a training-free selective positional controller for direct high-resolution remote-sensing generation with RoPE-based diffusion transformers.
\method{} addresses activity-agnostic positional control and attention allocation without explicit regional control in heterogeneous scenes by selecting a compact active-pair bank, performing frequency blending and local-orientation-aware Q/K modulation within it, and reweighting regional image-token K/V according to relevance and structural variation.
Across six high-resolution settings from $1536{\times}1536$ to $2560{\times}2560$, \method{} achieves state-of-the-art CLIP, Aesthetic, and HPSv2 performance, with larger gains under stronger extrapolation, and improves all three metrics across four external prompt sources and alternative positional schedules.
These results support selective positional and attention control as an effective strategy for large-canvas remote-sensing synthesis.

\section*{Acknowledgments}

This work was supported in part by the Natural Science Basic Research Program of Shaanxi (Program No. 2026JC-YXQN-226) and in part by the Natural Science Foundation of China under Grant 62306241, 62576284, and 62376216.

\bibliography{references}

\end{document}